\documentclass[english]{cccconf}
\usepackage[comma,numbers,square,sort&compress]{natbib}
\usepackage{epstopdf}
\usepackage{amsmath,amssymb,amsfonts}
\usepackage[utf8]{inputenc}
\begin{document}

\title{Prescribed Performance Sliding Mode Control for  Underactuated Tower Cranes with  Uncertain Disturbance}

\author{Yingying Dong\aref{amss},
        Kai Wang\aref{amss},
        Xue Li\aref{hit}\textsuperscript{*},
        Xin Ma\aref{amss}\textsuperscript{*}}



\affiliation[amss]{School of Control Science and Engineering, Shandong University, Jinan 250061
        \email{maxin@sdu.edu.cn}}
\affiliation[hit]{Inspur Academy of Science and Technology, Jinan 250014, China
        \email{lixue04@inspur.com}}

\maketitle

\begin{abstract}
The control of underactuated tower cranes in dynamic environments requires robust strategies capable of managing uncertain disturbances, ensuring precise positioning, and minimizing payload swing. Although robust, conventional sliding mode control (SMC) methods often suffer from chattering phenomena and lack guaranteed transient performance. To address these issues, this paper proposes a novel control scheme that integrates prescribed performance control (PPC), a neural network (NN) disturbance approximator, and a SMC design based on a super-twisting algorithm (STA). First, constrained tracking errors are transformed into equivalent unconstrained ones via prescribed performance functions (PPFs), thereby enforcing preassigned transient and steady-state behavioral bounds. Subsequently, an online neural network is employed to approximate unknown disturbances for feedforward compensation. Concurrently, a super-twisting-based SMC law is designed to achieve finite-time convergence while attenuating chattering. The global finite-time stability of the resulting closed-loop system is rigorously established through Lyapunov analysis. The simulation results verify that the proposed controller achieves rapid and accurate positioning along with effective suppression of payload swings.
\end{abstract}

\keywords{Prescribed Performance Control,Underactuated Tower Crane, Super-twisting Control, Neural Network, Finite-time Convergence}

\footnotetext{%
This work is supported by Shandong Provincial Marine Science and Technology Achievements Transfer and Transformation Center (Innovation and Entrepreneurship Community) ”Jiebang Guashuai” Project under Grant 2024JBGS05.}

\section{Introduction}
\label{intro}
Tower cranes, as representative underactuated mechanical systems, feature strong nonlinearity, high coupling, and fewer control inputs than degrees of freedom \cite{b1,b2}. They are widely used in construction and industrial sites due to their large working radius and high lifting capacity \cite{b3,b4}. The core control objectives include precise positioning of the jib and trolley while rapidly suppressing payload swing. However, the inherent underactuation, coupled with uncertain external disturbances such as wind loads and friction, makes the design of high-performance controllers challenging.

To address these challenges, various control strategies have been developed. Open-loop methods, such as trajectory planning \cite{b5} and input shaping \cite{b6}, can reduce swing but lack adaptability to disturbances. Closed-loop approaches, including adaptive control \cite{b7,b8}, energy-based control \cite{b9}, model-free control \cite{b10}, and sliding mode control (SMC) \cite{b11,b12}, improve robustness, but often suffer from slow convergence or chattering. To address these limitations, Qian et al. \cite{b13} developed an optimal learning sliding-mode controller based on adaptive dynamic programming (ADP) for dual cranes mounted on a ship subject to mismatched external disturbances. Xia et al. \cite{b14} designed a chattering-free sliding-mode controller for underactuated tower cranes, achieving simultaneous suppression of matched disturbances, finite-time convergence, and continuity of the sliding surface.

Although its robustness and convergence were significantly improved, this method does not explicitly enforce error constraints. When the desired trajectory or external disturbances vary rapidly, system errors may temporarily exceed safe bounds, affecting control performance and operational safety. The method in \cite{b15} proposed a system of prescribed performance control based on reinforcement learning for robotic arm systems driven by pneumatic muscle actuators. This method shows clear advantages in prescribed performance control and intelligent optimization. Meanwhile, the problem of disturbance compensation is addressed. The work in \cite{b16} combined ADRC with fuzzy PD control and employed data-driven tuning, enabling fast disturbance estimation. Zhang et al. \cite{b17} proposed an adaptive neural network tracking control method for double-pendulum tower crane systems, which successfully employs radial basis function neural networks to estimate unknown dynamics and input dead-zone nonlinearities, but the method does not adopt a finite-time convergence mechanism, leaving room for improvement in convergence speed and disturbance rejection under extreme working conditions.

To overcome these limitations, this paper proposes a novel finite-time sliding mode control scheme that integrates prescribed performance transformation, neural network disturbance approximation, and the super-twisting algorithm (STA). The main contributions are summarized as follows:
\begin{enumerate}
\item A prescribed performance function (PPF) is employed to transform the constrained tracking errors into unconstrained variables, ensuring preassigned transient and steady-state performance without complex constraint handling.
\item A radial basis function (RBF) neural network is designed to approximate the unknown disturbances online, and the approximated values are used for feedforward compensation, significantly enhancing the disturbance rejection capability.
\item A chattering-free sliding mode controller based on STA is developed for the transformed error dynamics, achieving finite-time convergence while suppressing output torque oscillations.
\item The global finite-time stability of the closed-loop system is rigorously proven via Lyapunov analysis.
\end{enumerate}
\begin{figure}[!htb]
  \centering
  \includegraphics[width=0.7\hsize]{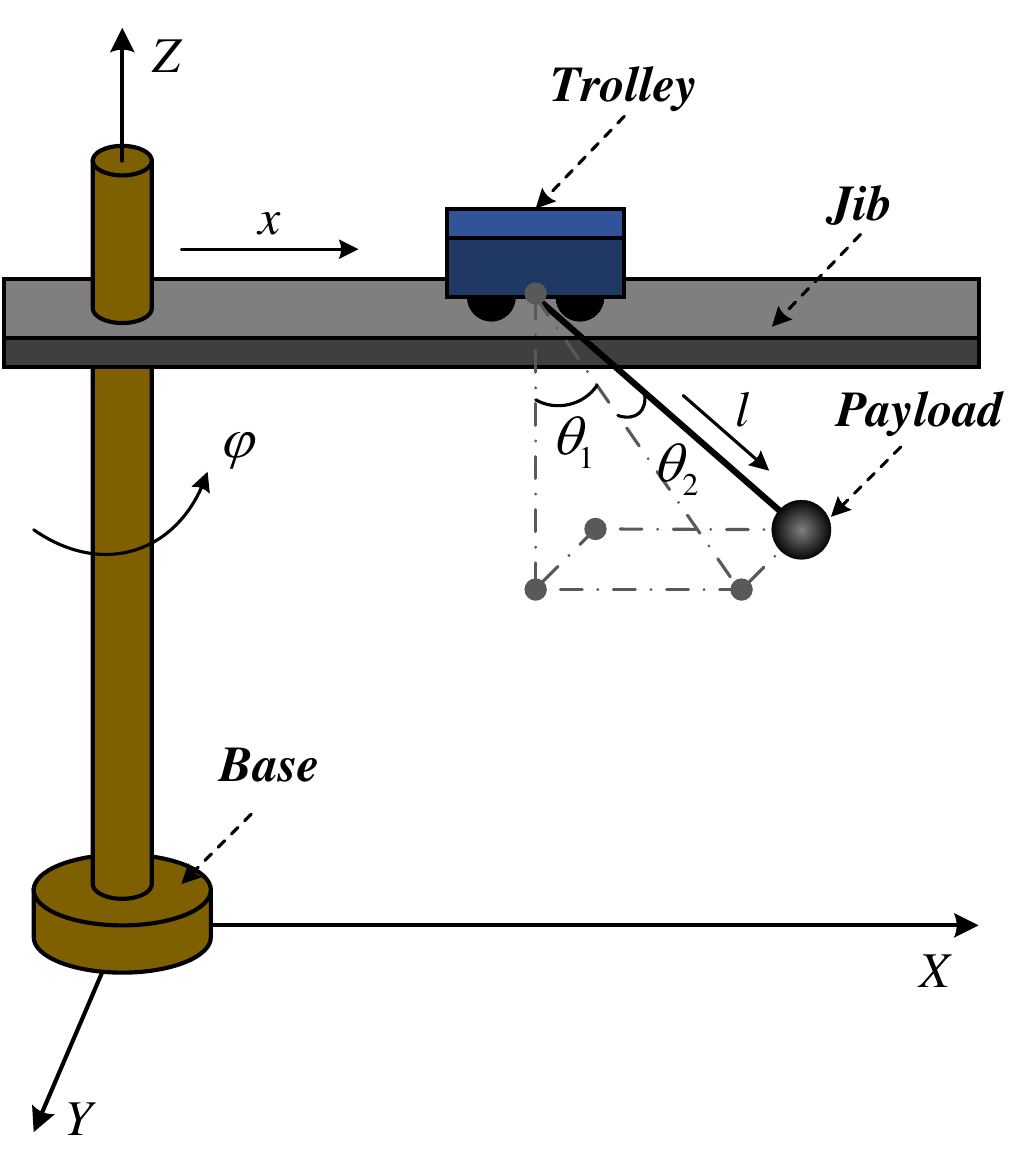}
  \caption{Tower crane model.}
  \label{fig1}
\end{figure}

The remainder of this paper is organized as follows. Section 2 presents the dynamic modeling and control objectives. Section 3 details the prescribed performance transformation, the design of the sliding surface and controller, and the neural network disturbance approximation. Stability analysis is provided in Section 4. The simulation results are given in Section 5, followed by conclusions in Section 6.

\section{Problem statement}
\subsection{Dynamics Modeling}

Based on the Lagrange method, the dynamics of the underactuated tower crane system can be expressed in matrix form as:
\begin{equation}
M(q)\ddot{q} + C(q,\dot{q})\dot{q} + G(q) = U + D
\end{equation}
where $M(q)$ is the symmetric inertia matrix, $C(q,\dot{q})$
denote the Centrifugal-Coriolis matrix, $G(q)$ describes the 
gravity vector, $q = [\varphi, x, \theta_1, \theta_2]^T$ represents the state vector, including the jib angle, trolley position, and two swing angles. The control input vector is $U = [T, F, 0, 0]^T$, where $T$ and $F$ denote the torque and force applied to the jib and trolley, respectively. The external disturbances are represented by $D = [d_1, d_2, 0, 0]^T$.

Solving for the acceleration yields:
\begin{equation}
\ddot{q} = M(q)^{-1}(U + D - C(q,\dot{q})\dot{q} - G(q))
\end{equation}
which can be further decomposed into:
\begin{equation}
\ddot{q} = P + O u + D_m
\end{equation}
where $P = [p_1, p_2, p_3, p_4]^T$,
$O=\begin{bmatrix}
o_{11}&o_{21}&o_{31}& o_{41} \\
o_{12}&o_{22}&o_{32}& o_{42}
\end{bmatrix}^T$, are derived from the system dynamics. The reduced control input is $u = [T, F]^T$, and the disturbance term is $D_m = M(q)^{-1}D = [d_{m1}, d_{m2}, d_{m3}, d_{m4}]^T$.

The tracking errors are defined as:
\begin{equation}
e_i = q_i - q_{id}, \dot{e}_i = \dot{q}_i - \dot{q}_{id}.
\end{equation}
where $q_{id}$ denotes the desired trajectory for each state variable.

In general, the primary control objective of a tower crane system is to achieve precise load positioning while minimizing payload oscillation during motion. Mathematically, this objective can be formulated as follows:
\begin{equation}\begin{aligned}
&lim_{t\to t_m}\varphi(t)=\varphi_d,\lim_{t\to t_m}x(t)=x_d,\\
&lim_{t\to t_m}\theta_1(t)=0,\lim_{t\to t_m}\theta_2(t)=0.
\end{aligned}\end{equation}
where $\varphi_d$, $x_d$, and $t_m$ represent the target angle of the jib, the target position of the trolley, and convergence time of system variables to their desired position, respectively.

\subsection{Prescribed Performance}

To guarantee predetermined transient and steady-state performance for the tracking errors $e_i$ and their derivatives $\dot{e}_i$, an exponential prescribed performance function (PPF)~\cite{b14} is adopted:
\begin{equation}
\rho_i(t) = (\rho_{i0} - \rho_{i\infty})e^{(-\omega_i t)} + \rho_{i\infty}, \quad i = 1,2,
\end{equation}
where $\rho_{i0}$, $\rho_{i\infty}$, and $\omega_it$ are positive constants representing the initial bound, steady-state bound, and convergence rate, respectively. The function $\rho(t)$ monotonically decreases from $\rho_0$ to $\rho_\infty$, thereby specifying a shrinking allowable bound for the tracking error.

Accordingly, the tracking error $e(t)$ is constrained by

\begin{equation}
-\delta \rho(t) < e(t) < \rho(t), \quad \text{if } e(0) > 0,
\end{equation}
where $\delta$ $(0 < \delta \le 1)$ defines the asymmetry between the upper and lower bounds.

The normalized error, constrained within prescribed performance boundaries, is defined as:
\begin{equation}
z_i = \frac{e_i}{\rho_i}, \quad -\delta < z_i < 1,
\label{eq:normalized_error}
\end{equation}

Its time derivative is obtained as:
\begin{equation}
\dot{z}_i = \frac{1}{\rho_i} (\dot{e}_i - z_i \dot{\rho}_i).
\label{eq:normalized_error_derivative}
\end{equation}

The constrained normalized error is transformed to an unconstrained variable via:
\begin{equation}
\varepsilon_i = T(z_i) = \ln \frac{\delta_i + z_i}{1 - z_i},
\label{eq:error_transformation}
\end{equation}

The derivative of the transformation function, which ensures invertibility and monotonicity, is:
\begin{equation}
r(z_i) = \frac{d\varepsilon_i}{dz_i} = \frac{\delta_i + 1}{(\delta_i + z_i)(1 - z_i)} > 0,
\label{eq:transformation_derivative}
\end{equation}

A comprehensive gain function combining the transformation derivative and performance function is defined as:
\begin{equation}
\beta_i(z_i, t) = \frac{r(z_i)}{\rho_i(t)},
\label{eq:comprehensive_gain}
\end{equation}

Finally, the time derivative of the transformed error, which serves as a key variable in controller design, is expressed as:
\begin{equation}
\dot{\varepsilon}_i = \frac{r(z_i)}{\rho_i} (\dot{e}_i - z_i \dot{\rho}_i) = \beta_i \left(\dot{e}_i - \frac{\dot{\rho}_i}{\rho_i} e_i\right) = \beta_i (\dot{e}_i - \phi_i e_i).
\label{eq:transformed_error_derivative}
\end{equation}
where $\phi_i = \dot{\rho}_i / \rho_i$.

\section{Controller Development}
\subsection{Design of Control Law}
Based on the transformed error variable $\varepsilon$, a sliding-mode surface is designed as:
\begin{equation}
s_{\varepsilon} = \dot{\varepsilon} + \int_{0}^{t}\left(k_{1}\left|\varepsilon\right|^{\alpha_{1}}\mathrm{sign}(\varepsilon) + k_{2}\left|\dot{\varepsilon}\right|^{\alpha_{2}}\mathrm{sign}(\dot{\varepsilon})\right)dt
\end{equation}
where $\alpha_1\in(0,1)$, $\alpha_2 = \frac{2\alpha_1}{1+\alpha_1}$, and $k_1$, $k_2$ are diagonal matrices. Differentiating the sliding surface yields:
\begin{equation}
\dot{s}_{\varepsilon} = \ddot{\varepsilon} + k_{1}\left|\varepsilon\right|^{\alpha_{1}}\mathrm{sign}(\varepsilon) + k_{2}\left|\dot{\varepsilon}\right|^{\alpha_{2}}\mathrm{sign}(\dot{\varepsilon})
\end{equation}
Substituting the system dynamics and simplifying, we obtain:
\begin{equation}
\dot{s}_{\varepsilon} = -\int_{0}^{t} K \mathrm{sign}(s_\varepsilon) dt - \lambda |s_\varepsilon|^{\frac{1}{2}} \mathrm{sign}(s_\varepsilon) + \beta \hat{D}_m.
\end{equation}
 where $K$ and $\lambda$ are diagonal matrices and the gain matrix $\Lambda$ is defined as:
\begin{equation}
\Lambda = \frac{1}{\beta} (O^T O)^{-1} O^T
\end{equation}
The control law is designed as:
\begin{equation}
u = \Lambda (-\beta \hat{D}_m + u_{eq} + u_{sw})
\end{equation}
where the equivalent control term $u_{eq}$ is given by:
\begin{equation}\begin{aligned}
u_{eq}
& = -\beta P - \dot{\beta} (\dot{e} - \phi e) + \beta (\ddot{q}_d + \dot{\phi} e + \dot{e} \phi)\\
&- k_{1}\left|\varepsilon\right|^{\alpha_{1}}\mathrm{sign}(\varepsilon) -k_{2}\left|\dot{\varepsilon}\right|^{\alpha_{2}}\mathrm{sign}(\dot{\varepsilon})
\end{aligned}\end{equation}
The super-twisting control term $u_{sw}$ is:
\begin{equation}
u_{sw} = -\int_{0}^{t} K \mathrm{sign}(s_\varepsilon) dt - \lambda |s_\varepsilon|^{\frac{1}{2}} \mathrm{sign}(s_\varepsilon).
\end{equation}

\subsection{Neural Network Disturbance Approximation}

To accurately estimate the disturbance term $\hat{D}_m$ in the presence of uncertain external disturbances, a radial basis function (RBF) neural network is employed. The neural network is designed to approximate the transformed disturbance term $\beta \hat{D}_m$, which can be expressed as:
\begin{equation}
\beta \hat{D}_m = \tilde{W}^T \sigma(X) + \epsilon,
\end{equation}
where $\tilde{W} = W^* - \hat{W}$ represents the weight estimation error, with $W^*$ being the ideal weight matrix and $\hat{W}$ the estimated weight matrix. The activation function vector is denoted by $\sigma(X)$, and $\epsilon$ is the neural network approximation error satisfying $|\epsilon| \leq \epsilon^*$.

Given the transformation of tracking errors through the prescribed performance function, the input vector $X$ for the neural network should comprehensively capture the system dynamics and transformed error states. The neural network input is selected as:
\begin{equation}
X = \left[ \varepsilon, \dot{\varepsilon}, q^T, \dot{q}^T, \rho, \dot{\rho}, \beta, \dot{\beta} \right]^T.
\end{equation}

This input vector selection ensures that the neural network captures both the original system dynamics and the performance transformation characteristics, enabling accurate disturbance estimation in the transformed error space.

The weight update law for the neural network is designed based on Lyapunov stability analysis as:
\begin{equation}
\dot{\hat{W}} = \Gamma \sigma(X) s_\varepsilon^T,
\end{equation}
where $\Gamma = \Gamma^T > 0$ is a positive definite adaptation gain matrix.

The control law with neural network compensation is then formulated as:
\begin{equation}
\begin{aligned}
u = \Lambda \Bigg( &-\hat{W}^T \sigma(X) - \beta P - \dot{\beta}(\dot{e} - \phi e) + \beta(\ddot{q}_d + \dot{\phi}e + \dot{e}\phi) \\
&- k_1 | \varepsilon |^{\alpha_1} \text{sign}(\varepsilon) - k_2 | \dot{\varepsilon} |^{\alpha_2} \text{sign}(\dot{\varepsilon}) \\
&- \int_0^t K \text{sign}(s_\varepsilon) d\tau - \lambda |s_\varepsilon|^{\frac{1}{2}} \text{sign}(s_\varepsilon) \Bigg)
\end{aligned}
\end{equation}

\section{Stability Analysis}
\subsection{Global Stability Analysis}

To analyze the stability of the proposed control system, consider the following Lyapunov function candidate:
\begin{equation}
V = \frac{1}{2} s_\varepsilon^T s_\varepsilon + \frac{1}{2} \text{tr}(\tilde{W}^T \Gamma^{-1} \tilde{W})
\end{equation}

Taking the time derivative of (25) and substituting the conclusions of (15), (22), (23)into the resulting equation,considering the boundedness of the neural network approximation error $|\epsilon| \leq \epsilon^*$, and selecting the control gain $K$ to satisfy $K \geq \epsilon^*$,one has:
\begin{equation}
\begin{aligned}
\dot{V} &= s_\varepsilon^T \dot{s}_\varepsilon - \text{tr}(\tilde{W}^T \Gamma^{-1} \dot{\hat{W}}) \\
&= s_\varepsilon^T \Bigl( -\int_0^t K \text{sign}(s_\varepsilon) d\tau - \lambda |s_\varepsilon|^{\frac{1}{2}} \text{sign}(s_\varepsilon) \\
&+ \tilde{W}^T \sigma(X) + \epsilon \Bigr) - s_\varepsilon^T \tilde{W}^T \sigma(X) \\
&= s_\varepsilon^T \left( -\int_0^t K \text{sign}(s_\varepsilon) d\tau - \lambda |s_\varepsilon|^{\frac{1}{2}} \text{sign}(s_\varepsilon) + \epsilon \right) \\
&\leq -K \|s_\varepsilon\|_1 - \lambda \sum_{i=1}^{4} |s_{\varepsilon i}|^{\frac{3}{2}} + \|s_\varepsilon\|_1 \epsilon^* \\
&\leq -(K - \epsilon^*) \|s_\varepsilon\|_1 - \lambda \sum_{i=1}^{4} |s_{\varepsilon i}|^{\frac{3}{2}} \\
&\leq 0
\end{aligned}
\end{equation}

Since $\dot{V} \leq 0$, it follows that $V(t)$ is non-increasing and bounded. Therefore, both the sliding variable $s_\varepsilon$ and the weight estimation error $\tilde{W}$ are uniformly ultimately bounded, which guarantees the global stability of the closed-loop system.

\subsection{Finite-Time Convergence of Sliding Variable}

To prove the finite-time convergence of the sliding variable $s_\varepsilon$, we rewrite the sliding dynamics in the following form:
\begin{equation}
\begin{cases}
\dot{s}_\varepsilon = -\lambda |s_\varepsilon|^{\frac{1}{2}} \text{sign}(s_\varepsilon) + s_1 \\
\dot{s}_1 = -K \text{sign}(s_\varepsilon) + \beta \dot{\tilde{D}}_m
\end{cases}
\end{equation}
where we assume $|\beta \dot{\tilde{D}}_m| \leq \delta$, with $\delta > 0$ being a known bound.

Considering each component of the sliding variable separately, we have:
\begin{equation}
\begin{cases}
\dot{s}_{\varepsilon i} = -\lambda_i |s_{\varepsilon i}|^{\frac{1}{2}} \text{sign}(s_{\varepsilon i}) + s_{1i} \\
\dot{s}_{1i} = -K_i \text{sign}(s_{\varepsilon i}) + \beta \dot{\tilde{D}}_{mi}, \quad i = 1,2,3,4
\end{cases}
\end{equation}

Define the following state vector and matrices for stability analysis:
\begin{equation}
E = \begin{bmatrix}
s_{\varepsilon i}^{\frac{1}{2}} \text{sign}(s_{\varepsilon i}) \\
s_{1i}
\end{bmatrix}, \quad
F = \frac{1}{2} \begin{bmatrix}
4K_i + \lambda_i^2 & -\lambda_i \\
-\lambda_i & 2,
\end{bmatrix}
\end{equation}

\begin{equation}
A= \begin{bmatrix}
-\frac{1}{2}\lambda_i & \frac{1}{2} \\
-K_i & 0
\end{bmatrix}, \quad
B = \begin{bmatrix}
0 \\ 1
\end{bmatrix}, \quad
C = \begin{bmatrix}
1 & 0
\end{bmatrix}.
\end{equation}

Now, consider the Lyapunov function candidate for each subsystem:
\begin{equation}
V_{1} = E^TFE
\end{equation}

The time derivative of $E$ can be expressed as:
\begin{equation}
\dot{E} = \frac{1}{|s_{\varepsilon i}|^{\frac{1}{2}}} (AE + B\eta).
\end{equation}
where $\eta = |s_{\varepsilon i}|^{\frac{1}{2}} \beta \dot{\tilde{D}}_{mi}$.

Taking the time derivative of $V_{1}$ yields:
\begin{equation}
\begin{aligned}
\dot{V}_{1}
&\leq \frac{1}{|s_{\varepsilon i}|^{\frac{1}{2}}} E^T N E\leq -\frac{1}{|s_{\varepsilon i}|^{\frac{1}{2}}} q_{\min}(N) \|E\|_2^2\\
&\leq -\frac{q_{\min}(N)}{q_{\max}(F) |s_{\varepsilon i}|^{\frac{1}{2}}} V_{1} \leq -\frac{q_{\min}(N) q_{\min}^{\frac{1}{2}}(F)}{q_{\max}(F)} V_{1}^{\frac{1}{2}} \\
&= -\mu V_{1}^{\frac{1}{2}}
\end{aligned}
\end{equation}
where $\mu = \frac{q_{\min}(N) q_{\min}^{\frac{1}{2}}(F)}{q_{\max}(F)} > 0$,
\begin{equation}
N = \begin{bmatrix}
K \lambda_i + \frac{\lambda_i^2}{2} - \delta^2 - \frac{\lambda_i^2}{4} & \frac{\lambda_i - \lambda_i^2}{2} \\
\frac{\lambda_i - \lambda_i^2}{2} & \frac{\lambda_i - 2}{2}
\end{bmatrix}.
\end{equation}

The matrix $F$ satisfies the following inequality:
\begin{equation}
q_{\min}(F) \|E\|_2^2 \leq V_{1} \leq q_{\max}(F) \|E\|_2^2
\end{equation}
where $q_{\min}(F)$ and $q_{\max}(F)$ are the minimum and maximum eigenvalues of $F$, respectively.

Furthermore, we have the following relationships:
\begin{equation}
\frac{V_{1}}{q_{\max}(F)} \leq \|E\|_2^2, |s_{\varepsilon i}|^{\frac{1}{2}} \leq \|E\|_2 \leq \frac{V_{1}^{\frac{1}{2}}}{q_{\min}^{\frac{1}{2}}(F)}.
\end{equation}

If the control parameters are selected to satisfy the following conditions:
\begin{equation}
\begin{cases}
\lambda_i > 2 \\
K_i \lambda_i + \frac{\lambda_i^2}{4} - \delta^2 > 0 \\
(4\lambda_i - 8)K_i - (4\lambda_i - 8)\delta^2 - \lambda_i^2 > 0.
\end{cases}
\end{equation}
then $N_i$ is positive definite, and we can obtain:

According to the finite-time stability theory, this implies that each sliding variable component $s_{\varepsilon i}$ converges to zero in finite time. The convergence time $T_{si}$ satisfies:
\begin{equation}
T_{s} \leq \frac{2V_{1}^{\frac{1}{2}}(0)}{\mu}.
\end{equation}

\section{Simulation Results and Analysis} \label{sec:simulation}

In this section, two groups of numerical simulations are carried out to validate the effectiveness and superiority of the proposed prescribed performance super-twisting sliding mode control method. All simulations are implemented in MATLAB/Simulink environment. 

The system parameters used in simulations are set as follows: trolley mass $M_t = 3.5$ kg, payload mass $m_p = 1.0$ kg, cable length $l = 0.6$ m, jib inertia moment $J = 5.0$ kg·m$^2$, and gravitational constant $g = 9.8$ m/s$^2$. The friction coefficients are selected as $F_{r\varphi1} = 4.4$, $F_{r\varphi2} = -0.5$, $\rho_\varphi = 100$, $F_{rx1} = 4.4$, $F_{rx2} = -0.5$, and $\rho_x = 100$.

\textbf{Case 1: Comparison with another controller}

In this group, the proposed method is compared with the conventional PD control method to demonstrate its superior control performance. The initial conditions are set as zero:
\[
\varphi(0) = 0\ \mathrm{deg}, x(0) = 0\ \mathrm{m}, \theta_1(0) = 0\ \mathrm{deg},\ \theta_2(0) = 0\ \mathrm{deg}.
\]

The desired trajectories for the jib and trolley are designed using cycloidal motion profiles to ensure smooth acceleration and deceleration, which are given by:
\[
\varphi_d(t) = 
\begin{cases}
45\left(\dfrac{t}{4} - \dfrac{1}{2\pi}\sin\left(\dfrac{\pi t}{2}\right)\right)\ \mathrm{deg}, & 0 \leq t < 4\ \mathrm{s} \\
45\ \mathrm{deg}, & t \geq 4\ \mathrm{s}
\end{cases}
\]
\[
x_d(t) = 
\begin{cases}
\left(\dfrac{t}{4} - \dfrac{1}{2\pi}\sin\left(\dfrac{\pi t}{2}\right)\right)\ \mathrm{m}, & 0 \leq t < 4\ \mathrm{s} \\
1\ \mathrm{m}, & t \geq 4\ \mathrm{s}
\end{cases}
\]

The control gains for the PD controller are selected through trial-and-error method to achieve the best possible performance:
$k_{p\varphi} = 15$, $ k_{d\varphi} = 20$, $ k_{px} = 7$,  $k_{dx} = 10$. The prescribed performance function parameters in ~\cite{b15} are set as $\rho_{10} = \rho_{20} = 0.5$, $\rho_{30} = \rho_{40} = 0.15$, $\rho_{1\infty} = \rho_{2\infty} = 0.01$, $\rho_{3\infty} = \rho_{4\infty} = 0.05$,  and $\omega_1 = \omega_2 =\omega_3 = \omega_4= 1$. 

\begin{figure}[!htb]
  \centering
  \includegraphics[width=1\hsize]{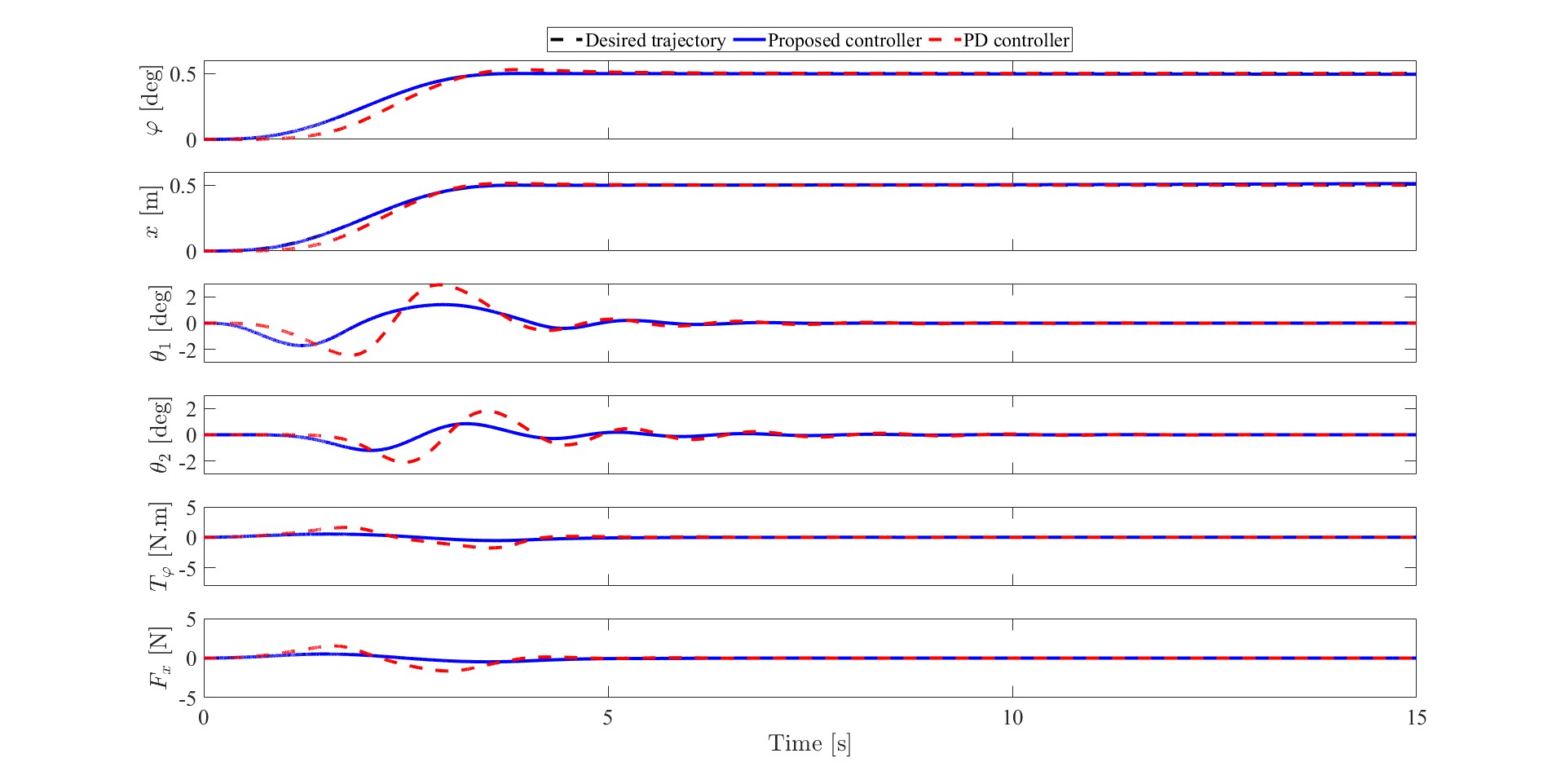}
  \caption{Simulation results of group 1.}
  \label{fig2}
\end{figure}

In the first simulation group, comparative results between the proposed method and the conventional PD control method are presented. As shown in Fig.~\ref{fig2}, the proposed method can track the desired trajectories of the jib and trolley rapidly and smoothly, achieving accurate positioning within 4~s without significant overshoot. In contrast, although the PD controller also reaches the target positions, its response exhibits noticeable overshoot and oscillation with a slower convergence rate. Specifically, the proposed method reduces the maximum tracking error of the jib angle from 0.152$^\circ$ under PD control to 0.003$^\circ$, and that of the trolley position from 0.0008~m to 0.0001~m. 

Regarding payload swing suppression, the proposed method confines the maximum swing amplitudes to within 5.30$^\circ$ ($\theta_1$) and 2.87$^\circ$ ($\theta_2$), and the residual swings approach zero after 6~s. The PD controller yields corresponding maximum swing angles of 8.99$^\circ$ and 5.80$^\circ$ with significant persistent oscillations. Furthermore, as observed from the control input curves, the torque and force signals generated by the proposed method are smooth and chatter-free, demonstrating the advantage of the super-twisting algorithm in suppressing high-frequency oscillations while also reducing control energy consumption.

\textbf{Case 2: Under matched disturbances } 

In this group,to verify the robustness of the proposed control method against matched disturbances, time-bounded external disturbances are introduced at the control inputs. The disturbance model simulates practical operating conditions including actuator errors and external interferences, exhibiting typical characteristics of matched disturbances.
\begin{equation}
d_T(t)=8\sin(0.5\pi t) + 0.5\zeta, \quad 7\ \text{s} \leq t \leq 8\ \text{s}
\end{equation}
\begin{equation}
d_F(t)=4\cos(0.4\pi t) + 0.3\zeta, \quad 7\ \text{s} \leq t \leq 8\ \text{s}
\end{equation}
where $d_T(t)$ and $d_F(t)$ represent matched disturbances acting on the torque and force control channels, respectively, and $\zeta = 0.005$ denotes a constant external disturbance bias. The disturbances consist of sinusoidal components representing periodic disturbances and random noise representing unmodeled dynamics.
\begin{figure}[!htb]
  \centering
  \includegraphics[width=1\hsize]{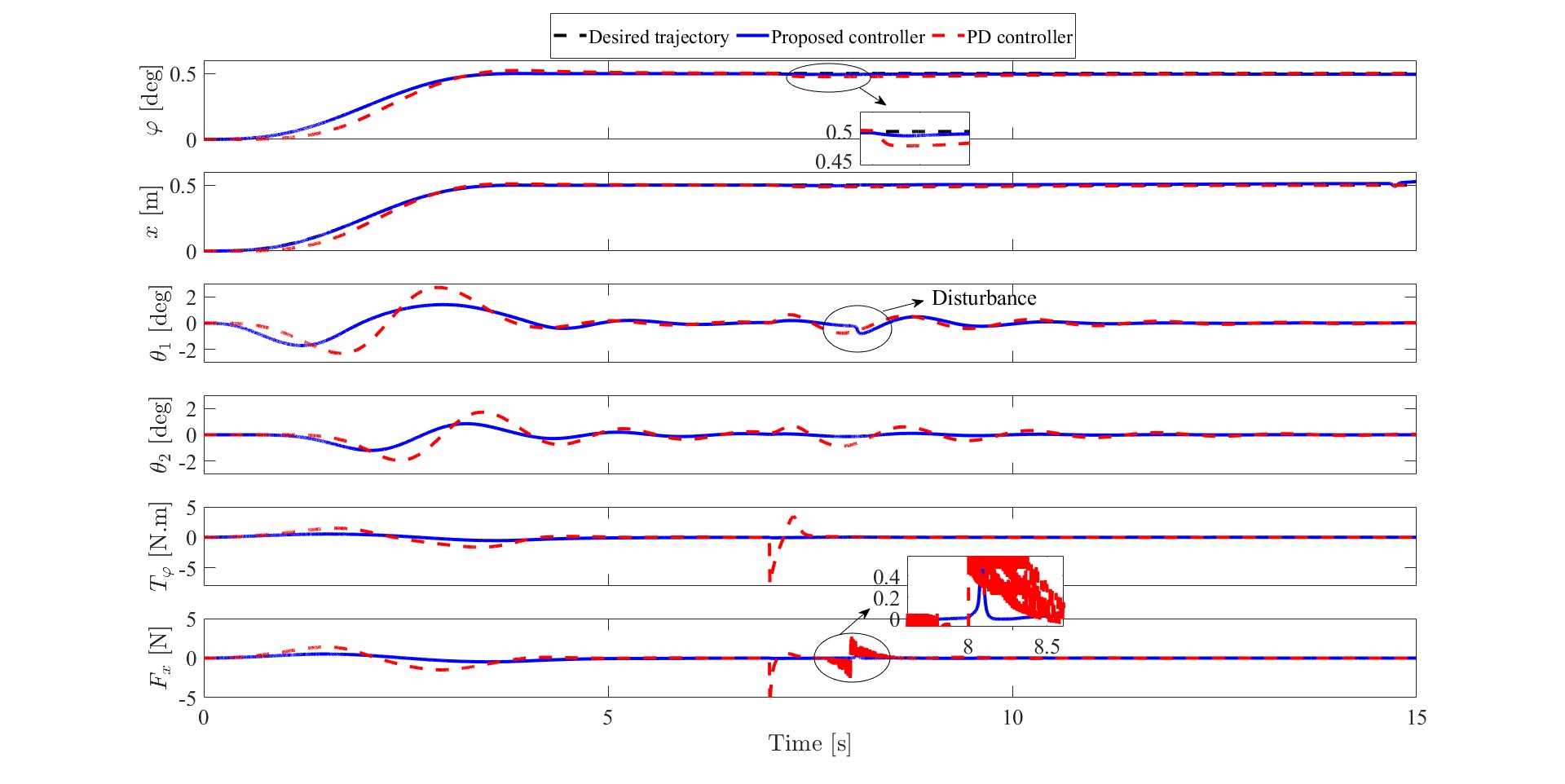}
  \caption{Simulation results of group 2.}
  \label{fig3}
\end{figure}
Fig.~\ref{fig3} further verifies the robustness of the proposed method under external matched disturbances. During the period of 7--8~s, disturbances composed of sinusoidal components and a random bias are applied to the control channels . Comparing the disturbance-free cases , it is evident that the tracking performance of the PD controller deteriorates significantly in the presence of disturbances: the jib angle error increases by 67.1\% and the trolley position error by 50.0\%, while the settling time extends from 8.2~s to 12.5~s. In contrast, the proposed method by virtue of the prescribed performance transformation and neural-network-based feedforward compensation, maintains the tracking errors within the predefined bounds with only minor fluctuations; its settling time increases slightly from 4.5~s to 5.8~s, a much smaller increment compared with the PD controller. 

Regarding the swing angle responses, the proposed method rapidly suppresses the payload swing induced by the disturbances and keeps the swing amplitudes within a safe range, whereas the PD control exhibits larger and persistent swing oscillations. The results indicate that the proposed method retains excellent positioning accuracy and anti-swing performance even under strong disturbances, demonstrating good engineering robustness.

The superior disturbance rejection capability of the proposed method can be attributed to three key features: (1) the prescribed performance transformation guarantees bounded tracking errors regardless of disturbances, (2) the neural network provides accurate online disturbance estimation for feedforward compensation, and (3) the super-twisting sliding mode control ensures finite-time convergence without chattering.

\section{Conclusion}
This paper addresses the control challenge of achieving high-precision positioning and payload swing suppression for underactuated tower crane systems in dynamic environments by proposing a composite control strategy that integrates prescribed performance transformation, neural-network-based disturbance approximation, and super-twisting sliding mode control. By transforming the constrained tracking errors into unconstrained variables, the transient and steady-state performance of the system is explicitly guaranteed. The adoption of a radial basis function (RBF) neural network for online estimation and compensation of unknown disturbances enhances the disturbance rejection capability of the system. The sliding mode control based on the super-twisting algorithm achieves chatter-free finite-time convergence. The global finite-time stability of the closed-loop system is rigorously proven using Lyapunov theory. Simulation results demonstrate that, compared with conventional PD control, the proposed method exhibits significant advantages in terms of positioning accuracy, swing suppression, response speed, and control smoothness, while maintaining superior performance under strong disturbances. The method provides an effective solution for safe and precise control of tower cranes in practical complex working conditions. Future research may further explore control extensions under system parameter uncertainties, actuator saturation, and cooperative multi-crane operations.

\end{document}